\documentclass[letterpaper]{article}
\usepackage{aaai2027}  
\usepackage[hyphens]{url}  
\usepackage{graphicx} 
\usepackage{natbib}  
\usepackage{amsmath,amssymb}
\usepackage{pifont}
\usepackage{caption} 
\usepackage{algorithm}
\usepackage{algorithmic}

\usepackage{newfloat}
\usepackage{listings}
\DeclareCaptionStyle{ruled}{labelfont=normalfont,labelsep=colon,strut=off} 
\floatstyle{ruled}
\newfloat{listing}{tb}{lst}{}
\floatname{listing}{Listing}

\usepackage{booktabs}
\usepackage{multirow}
\usepackage{colortbl}
\usepackage{array}
\usepackage{afterpage}
\usepackage{placeins}
\definecolor{TableHighlight}{gray}{0.90}

\title{Flow-ReID: Cross-View Spherical Flow Matching for Aerial-Ground Person Re-Identification}
\author{
    Pingping Zhang\textsuperscript{\rm 1},
    Yakun Huo\textsuperscript{\rm 1},
    Shuai Hao\textsuperscript{\rm 2},
    Yizhuang Peng\textsuperscript{\rm 3},
    Yang Liu\textsuperscript{\rm 1}\corresponding
}
\affiliations{
    \textsuperscript{\rm 1}School of Future Technology, Dalian University of Technology\\
    \textsuperscript{\rm 2}College of Artificial Intelligence, Inner Mongolia Normal University\\
    \textsuperscript{\rm 3}Amazon\\
    zhpp@dlut.edu.cn, huoyakun@mail.dlut.edu.cn, hs@imnu.edu.cn, yizhuang.peng@outlook.com, ly@dlut.edu.cn
}
\begin{document}
\newlength\MotivateH\settoheight\MotivateH{\includegraphics[width=\columnwidth]{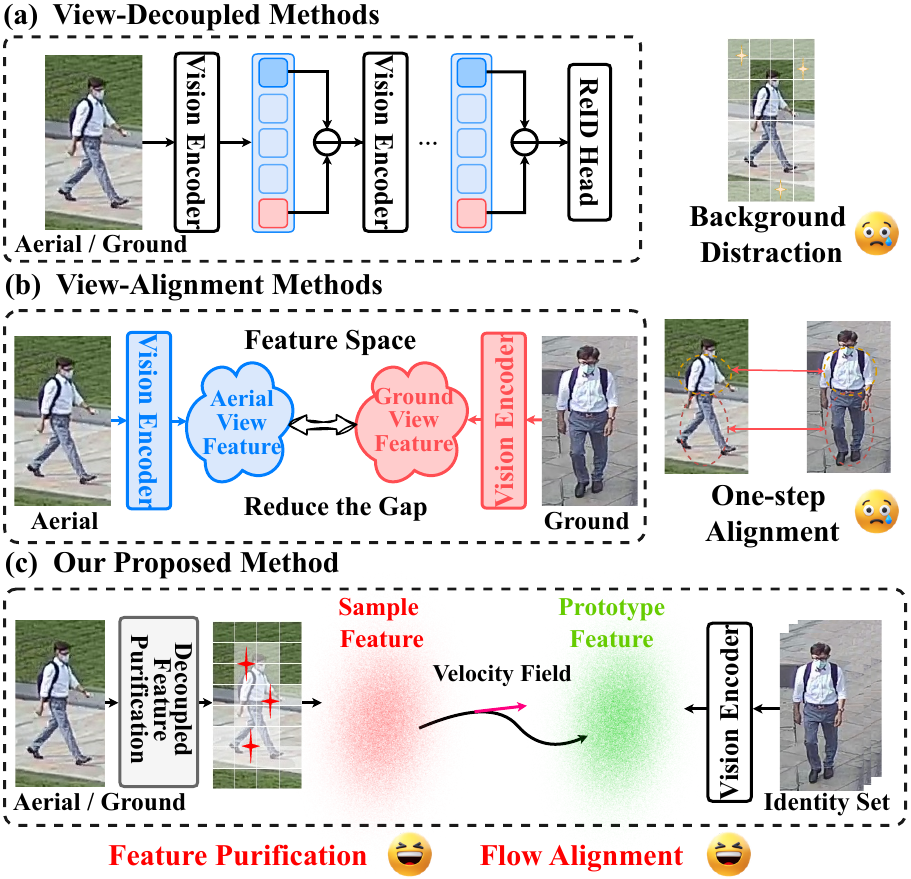}}

\maketitle

\begin{abstract}
Aerial-Ground Person Re-Identification (AGPReID) aims to retrieve the specific person captured by heterogeneous aerial and ground cameras views.
Existing methods typically bridge the cross-view gap through a one-step alignment in Euclidean space.
However, such a suboptimal alignment paradigm overlooks the progressive evolution of identity semantics under drastic viewpoint changes.
To address these issues, we propose Flow-ReID, a novel cross-view spherical flow matching framework for AGPReID.
Our proposed framework first uses slot attention to purify discriminative features by separating identity cues from view-related information and background distractions, and then progressively aligns identity representations through a continuous cross-view feature transport.
Technically, we introduce Decoupled Feature Purification (DFP) to decompose entangled patch tokens into identity, background, and view semantics through a competitive slot assignment.
In addition, we propose Cross-view Flow Matching (CFM) to learn a continuous spherical transformation path between aerial and ground representations.
It learns a view-conditioned tangent velocity field that progressively moves the source feature toward its cross-view identity prototype along spherical paths.
Extensive experiments on four public AGPReID benchmarks validate the effectiveness of our proposed methods.
\end{abstract}
\begin{links}
\link{Code}{https://github.com/Reflection0427/Flow-ReID}
\end{links}
\begin{figure}[!t]
\centering
\includegraphics[width=1.0\linewidth,height=\dimexpr\MotivateH+7pt\relax]{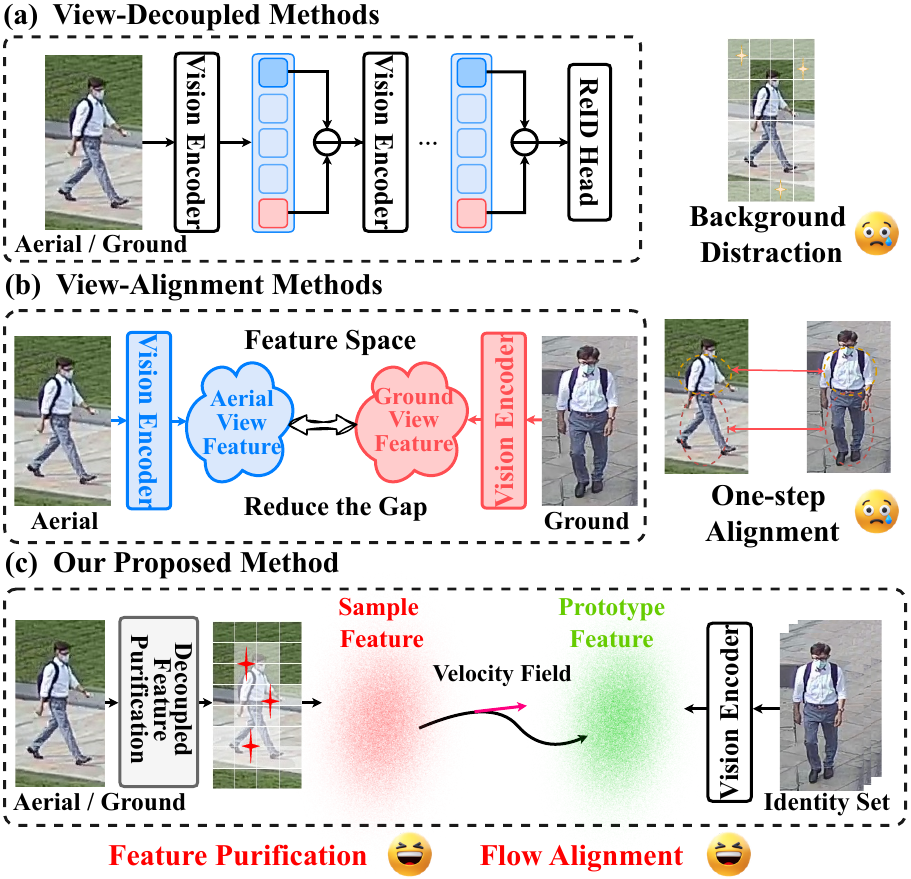}
\caption{Comparison of different AGPReID paradigms.
(a) View-decoupled methods separate view-related information.
(b) View-alignment methods align aerial and ground features in one step.
(c) Our method first purifies identity representations and then progressively aligns them across views via spherical flow matching.}
\label{fig:motivation}
\label{fig:motivate}
\end{figure}

\section{Introduction}
Person Re-Identification (ReID) aims to retrieve the same person across non-overlapping camera networks~\cite{zheng2015scalable,ye2021agw,wang2025fusionreid,yu2025climb,wang2026diffreid}.
Most existing ReID studies focus on homogeneous camera networks, such as ground-to-ground or aerial-to-aerial settings, which limit their applicability in complex real-world scenarios~\cite{wang2025apc,yu2025hpl,liu2026mambavreid,liu2026ppl,yu2026xreid,huo2026paths,wang2025demo,wang2025mambapro,wang2025idea,liu2026signal}.
With the increasing use of Unmanned Aerial Vehicles (UAVs), Aerial-Ground Person Re-Identification (AGPReID) has attracted growing attention for retrieving the same person across aerial and ground views~\cite{nguyen2023aerialground,nguyen2024agreidv2,zhang2024vdt}.
%
Compared with conventional ReID, AGPReID faces more variations in viewpoint, pedestrian scale, and background, making cross-view person retrieval more difficult.
Therefore, extracting robust identity feature representations under drastic viewpoint changes remains a key challenge.

Existing AGPReID methods can be summarized into two paradigms.
As shown in Fig.~\ref{fig:motivation}(a), view-decoupled methods remove view-related information from global features to obtain view-invariant identity representations~\cite{zhang2024vdt,wang2025dtst,zhang2026visa}.
Although this paradigm reduces viewpoint variations, it overlooks background distractions in extracting discriminative features.
This problem is more serious in aerial images, where persons occupy only a small region and backgrounds dominate in most cases.
Therefore, it is necessary to disentangle identity-related cues from background distractions.
To further bridge the cross-view gap, recent methods typically align aerial and ground features through a one-step alignment, as shown in Fig.~\ref{fig:motivation}(b).
However, this one-step alignment strategy cannot model the progressive evolution of identity semantics, leading to suboptimal feature representations~\cite{li2025gsalign,zheng2026svpr,wang2026sdreid}.
Under severe aerial-ground viewpoint changes, the same person appears at different scales, with different visible body regions and spatial layouts, resulting in inconsistent identity features.
Therefore, a progressive alignment process is needed to bridge this cross-view gap.
Based on the above analysis, we argue that AGPReID should be formulated as a continuous identity feature transport problem between aerial and ground views.
Therefore, we leverage flow matching to learn a velocity field that progressively transports source-view features toward the cross-view identity prototype.

To address the above issues, we propose a novel cross-view spherical flow matching framework named \textbf{Flow-ReID} for AGPReID.
It comprises two key modules: \textbf{Decoupled Feature Purification (DFP)} and \textbf{Cross-view Flow Matching (CFM)}.
Technically, we first employ the visual encoder of CLIP~\cite{radford2021clip} to extract patch tokens from aerial and ground images.
Then, DFP performs a competitive slot assignment to decompose the patch tokens into identity, background, and view semantics.
The identity slot aggregates identity-related cues, while the background and view slots capture background distractions and viewpoint variations, respectively.
Based on the purified representations, CFM formulates the cross-view alignment as a continuous identity feature transport process.
It learns a view-conditioned tangent velocity field that progressively moves the source feature toward its cross-view identity prototype along spherical paths.
The velocity field provides progressive supervision along the whole path, which aligns the source feature with its cross-view identity prototype while preserving the spherical structure of normalized features.
With the proposed modules, Flow-ReID can learn robust identity representations under severe aerial-ground viewpoint changes.
Extensive experiments on four public AGPReID benchmarks demonstrate the effectiveness of the proposed framework.

In summary, our main contributions are as follows:
\begin{itemize}
    \item We propose \textbf{Flow-ReID}, a novel cross-view spherical flow matching framework for AGPReID.
    \item We propose \textbf{Decoupled Feature Purification (DFP)} to decompose patch tokens into identity, background, and view semantics, producing purified representations.
    \item We develop \textbf{Cross-view Flow Matching (CFM)} to formulate aerial-ground alignment as a continuous identity feature transport along spherical paths.
    \item Extensive experiments on four public AGPReID benchmarks, \emph{i.e.}, AGReID.v1, AGReID.v2, CARGO, and LAGPeR, validate the effectiveness of our method.
\end{itemize}
\section{Related Work}
\subsection{Aerial-Ground Person Re-identification}
AGPReID aims to retrieve the same person across aerial and ground camera views.
Technically, Nguyen et al.~\cite{nguyen2023aerialground} propose an attribute-assisted dual-stream model with the first dataset AG-ReID.v1, and later extend it to AG-ReID.v2~\cite{nguyen2024agreidv2}.
Subsequent benchmarks include CARGO~\cite{zhang2024vdt}, LAGPeR~\cite{wang2025secap}, G2APS-ReID~\cite{zhang2023g2aps}, and CP2108~\cite{zheng2026svpr}.
VDT~\cite{zhang2024vdt} introduces view tokens to separate view-related information.
DTST~\cite{wang2025dtst} dynamically selects discriminative tokens, while SeCap~\cite{wang2025secap} adopts self-calibrated prompts.
LATex~\cite{hu2026latex} leverages attribute-based textual knowledge, while SD-ReID~\cite{wang2026sdreid} and ImagineReID~\cite{wang2026imaginereid} use diffusion models to imitate view-specific features.
SVPR-ReID~\cite{zheng2026svpr} progressively refines fine-grained cues with viewpoint and attribute semantics.
ViSA~\cite{zhang2026visa} employs view-aware expert tokens and graph reasoning, and HiHR~\cite{yang2026hihr} adopts hierarchical hyperbolic learning.
Recent works further extend AGPReID to video-based and far-distance scenarios~\cite{nguyen2025agvpreid,hambarde2026vreidxfd,yang2026sasvpreid}.
However, these methods overlook the distracted backgrounds.
In contrast, we employ slot attention to decompose visual information into identity, background, and view semantics.
\subsection{Flow Matching for Feature Learning}
Flow Matching (FM) learns a time-conditioned velocity field to transport samples along a predefined probability path between source and target distributions~\cite{lipman2023flowmatching,liu2023rectifiedflow,tong2024improving,chen2024riemannian}.
Early studies mainly applied flow matching to high-quality image generation.
Recent studies try to extend flow matching to cross-modal feature alignment.
Most of them learn cross-modal velocity fields that progressively align image features with the corresponding text representations~\cite{jiang2026crossmodalflows}.
Beyond image generation and cross-modal alignment, flow matching has also been explored in other visual tasks, such as monocular depth estimation, semantic segmentation, and composed image retrieval~\cite{gui2025depthfm,he2026flowcomposer,he2026flowcir}.
These studies demonstrate that flow matching can model continuous transformations between heterogeneous feature distributions.
However, the continuous feature transport across aerial and ground viewpoints remains underexplored.
To address this limitation, we propose Cross-view Flow Matching (CFM) to formulate the cross-view alignment as a continuous identity feature transport process.
It learns a view-conditioned velocity field and progressively transports the source feature toward its cross-view identity prototype along spherical paths.
\begin{figure*}[!t]
\centering
\includegraphics[width=1.0\linewidth]{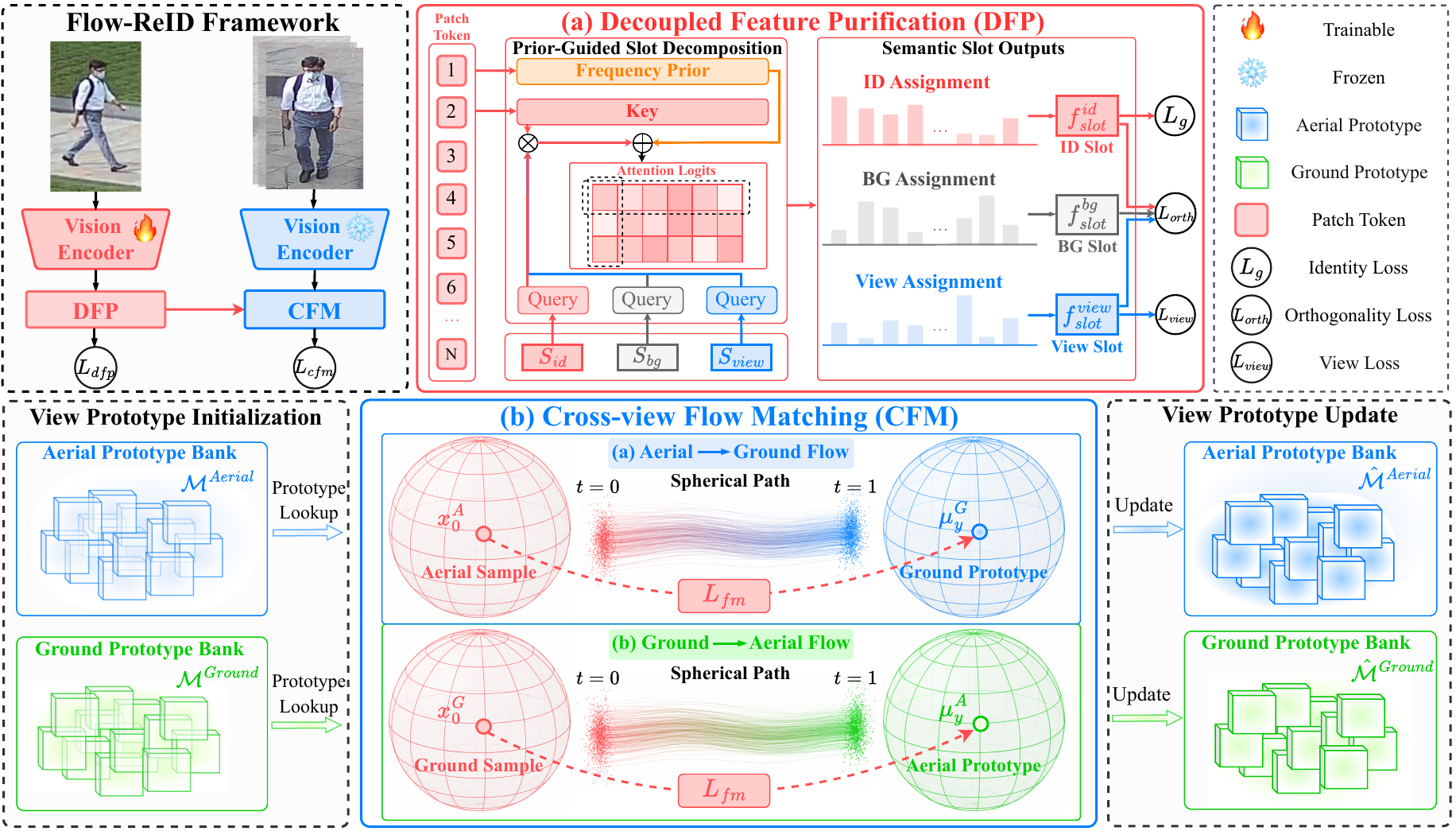}
\caption{Overview of our proposed framework.
First, the Decoupled Feature Purification (DFP) employs slot attention to decompose patch tokens into identity, background, and view semantics, producing purified feature representations.
Then, Cross-view Flow Matching (CFM) uses the same-identity cross-view
prototypes as transport targets and learns a view-conditioned
velocity field to progressively align
cross-view identity representations.}
\label{fig:pipeline}
\end{figure*}
\section{Our Proposed Method}
As illustrated in Fig.~\ref{fig:pipeline}, the proposed Flow-ReID consists of two main components: Decoupled Feature Purification (DFP) and Cross-view Flow Matching (CFM).
We describe these two key components in detail below.

\subsection{Generic Feature Extraction}
To extract generic feature representations from aerial and ground images, we employ the visual encoder $\Phi(\cdot)$ of CLIP~\cite{radford2021clip} as the backbone.
The training set is denoted as
$\mathcal{D}=\{(I_m,y_m,v_m)\}_{m=1}^{M}$,
where $I_m\in\mathbb{R}^{3\times H\times W}$ is the $m$-th
person image, $y_m\in\{1,\ldots,P\}$ is its identity label, and
$v_m\in\{A,G\}$ is its view label.
Here, $P$ is the total number of identities.
$A$ and $G$ are the aerial and ground views, respectively.
Given a training sample $(I,y,v)\in\mathcal{D}$, the visual encoder
produces one class token and $N$ patch tokens:
\begin{equation}
[\hat{f};f_1;\ldots;f_N]
=
\Phi(I),
\label{eq:feature_extraction}
\end{equation}
where $\hat{f}\in\mathbb{R}^{D}$ is the class token and $f_n\in\mathbb{R}^{D}$ is the $n$-th patch token, with $n\in\{1,\ldots,N\}$.
\subsection{Decoupled Feature Purification}
To obtain discriminative identity representations across viewpoints and suppress irrelevant view and background distractions, we propose the Decoupled Feature Purification (DFP).
Note that existing methods~\cite{zhang2024vdt,wang2026sdreid} mainly focus on separating view-specific information from identity representations.
However, the background distraction is overlooked, especially in aerial images where the person occupies only a small area of the scene.
To address these issues, we first decouple the patch tokens into three competitive semantic slots to separate identity, background, and view information.
For the input image with the view label $v$, the initial semantic slots are defined as:
\begin{equation}
\left[
s_{\mathit{id}}^{0};\,
s_{\mathit{bg}}^{0};\,
s_{\mathit{view}}^{0}
\right]
=
\left[
e_{\mathit{id}};\,
e_{\mathit{bg}};\,
e_{\mathit{view}}+e_v
\right]
+
\operatorname{MLP}_{\mathrm{init}}(\hat{f}),
\label{eq:base_slot_initialization}
\end{equation}
where
$s_{\mathit{id}}^{0},s_{\mathit{bg}}^{0},s_{\mathit{view}}^{0}\in\mathbb{R}^{D}$ are the initial identity, background, and view slots, respectively.
$e_{\mathit{id}},e_{\mathit{bg}},e_{\mathit{view}}\in\mathbb{R}^{D}$ are randomly initialized learnable parameters, and $e_v=\operatorname{Emb}(v)\in\mathbb{R}^{D}$ is the learnable embedding of the view label $v$.
$\operatorname{MLP}_{\mathrm{init}}(\cdot)$ maps the class token to an image-specific offset of the three slots, so that the slots start from the global image semantics.
We inject the view embedding only into the view slot for an explicit view-conditioned initialization.

\par\noindent\textbf{Prior-Guided Slot Decomposition.}
Given the initialized slots and patch-token sequence, we iteratively decompose the patch tokens to the identity, background, and view slots.
At the $\ell$-th iteration, the $j$-th slot is projected to a query $Q_j^\ell=\operatorname{LN}(s_j^\ell)W_Q$.
For each patch token, we generate the key and value as $K_n=\operatorname{LN}(f_n)W_K$ and $V_n=\operatorname{LN}(f_n)W_V$, respectively.
Here, $\operatorname{LN}$ is the layer normalization.
$W_Q,W_K,W_V\in\mathbb{R}^{D\times D}$ are learnable projection matrices.
Since the person occupies only a small region in aerial images, we further estimate a background score for each patch token with a learnable scorer $\sigma(g(\operatorname{LN}(f_n)))$, where $g(\cdot)$ is a linear layer and $\sigma(\cdot)$ is the sigmoid function.
The slot-specific biases are defined as
$\beta_{\mathit{id},n}=\beta_{\mathit{view},n}=1-\sigma(g(\operatorname{LN}(f_n)))$ and
$\beta_{\mathit{bg},n}=\sigma(g(\operatorname{LN}(f_n)))$.
In addition, since frequency-stable tokens are more likely to be foreground~\cite{shi2026vision}, we compute a stability score $c_n\in[-1,1]$ from the local high-frequency residual of patch tokens, and set $\gamma_{\mathit{id},n}=c_n$, $\gamma_{\mathit{bg},n}=-c_n$, and $\gamma_{\mathit{view},n}=0$.
For each patch token, the three semantic slots compete for its assignment according to the feature similarity and the two priors:
\begin{equation}
A_{j,n}^{\ell}
=
\operatorname{Softmax}_{j}
\left(
\frac{
(Q_j^\ell)^{\top}
K_n
}{
\sqrt{D}
}
+
\lambda_{b}\,\beta_{j,n}
+
\lambda_{f}\,\gamma_{j,n}
\right),
\label{eq:slot_assign}
\end{equation}
where $j\in\{\mathit{id},\mathit{bg},\mathit{view}\}$ indexes the semantic slots.
$\lambda_{b}$ and $\lambda_{f}$ are balancing coefficients.
The softmax is performed along the slot dimension.
Thus, the identity, background, and view slots compete for each patch token.
The assignment weights are normalized over patch tokens within each slot:
\begin{equation}
\bar A_{j,n}^{\ell}
=
\frac{
A_{j,n}^{\ell}
}{
\sum_{r=1}^{N}
A_{j,r}^{\ell}
+\epsilon
},
\label{eq:slot_assignment_normalization}
\end{equation}
where $\epsilon$ is a small constant for numerical stability.
The slot-specific update is obtained by
$U_j^\ell=\sum_{n=1}^{N}\bar A_{j,n}^{\ell}V_n$.
For each semantic slot, we apply the following update:
\begin{equation}
\widetilde{s}_j^{\ell+1}=\operatorname{GRU}(U_j^\ell,s_j^\ell),
\label{eq:recurrent_gru}
\end{equation}
\begin{equation}
s_j^{\ell+1}=\widetilde{s}_j^{\ell+1}+\operatorname{MLP}(\operatorname{LN}(\widetilde{s}_j^{\ell+1})),
\label{eq:recurrent_mlp}
\end{equation}
where GRU is the gated recurrent unit~\cite{chung2014empirical}.
MLP is the multi-layer perceptron.
After the final refinement iteration, the output slots are denoted by
$F_{\text{slot}}=
[f_{\text{slot}}^{\text{id}};
f_{\text{slot}}^{\text{bg}};
f_{\text{slot}}^{\text{view}}]$.
The view slot is explicitly supervised by:
\begin{equation}
\mathcal{L}_{view}
=
\operatorname{CE}
\left(
C_v(f_{\text{slot}}^{\text{view}}),v
\right),
\label{eq:view_loss}
\end{equation}
where $C_v(\cdot)$ is the view classifier.
CE is the cross-entropy loss.
To reduce semantic redundancy, we employ a pairwise orthogonality regularizer.
Let
$\mathcal{P}=\{(\mathit{id},\mathit{bg}),(\mathit{id},\mathit{view}),(\mathit{bg},\mathit{view})\}$
denote the three slot pairs.
The regularizer is defined as:
\begin{equation}
\mathcal{L}_{\mathit{orth}}
=
\frac{1}{|\mathcal{P}|}
\sum_{(a,b)\in\mathcal{P}}
\left|
\frac{
\left(f_{\text{slot}}^a\right)^{\top}f_{\text{slot}}^b
}{
\left\|f_{\text{slot}}^a\right\|_2
\left\|f_{\text{slot}}^b\right\|_2
}
\right|,
\label{eq:orth_loss}
\end{equation}
where $f_{\text{slot}}^a$ and $f_{\text{slot}}^b$ denote the final
representations of slots $a$ and $b$, respectively.
By minimizing their absolute cosine similarity, $\mathcal{L}_{\mathit{orth}}$
encourages the three semantic slots to capture complementary information.
The loss for DFP is defined as:
\begin{equation}
\mathcal{L}_{dfp}
=
\lambda_{view}
\mathcal{L}_{view}
+
\lambda_{orth}
\mathcal{L}_{\mathit{orth}}.
\label{eq:dfp_loss}
\end{equation}

\subsection{Cross-view Flow Matching}
To bridge the cross-view gap, we propose Cross-view Flow Matching (CFM).
We formulate the cross-view alignment as a continuous feature transport problem on the unit hypersphere.
Given a purified identity representation as the source, CFM uses its same-identity cross-view prototype as the target and constructs a spherical path between them.
In this way, CFM provides progressive cross-view supervision along the whole path, rather than aligning only the two endpoints.

\par\noindent\textbf{Identity Representation.}
We fuse the class token and the purified identity slot as the identity representation:
\begin{equation}
\bar{f}
=
\operatorname{Norm}\!\left(
\operatorname{BN}\!\left(
W_{f}
\left[
\operatorname{Norm}(\hat{f});\,
\operatorname{Norm}(f_{\text{slot}}^{\text{id}})
\right]
\right)\right),
\label{eq:fused_feature}
\end{equation}
where $W_{f}\in\mathbb{R}^{D\times 2D}$ is a learnable projection, $\operatorname{BN}$ is the batch normalization, and $\operatorname{Norm}(\cdot)$ is $L_2$ normalization.

\par\noindent\textbf{View Prototype Bank.}
To provide stable identity-level targets, we maintain a view-aware prototype bank.
Let
$\mathcal{I}_y^v=\{i\mid y_i=y,\;v_i=v\}$
denote the index set of samples belonging to identity $y$
under view $v$.
For each identity $y$ and view $v$, the bank stores a mean prototype $\mu_y^v$ and a hard prototype $h_y^v$.
Before training, $\mu_y^v$ is initialized as the $L_2$-normalized mean of the class tokens extracted by the frozen pre-trained encoder over $\mathcal{I}_y^v$, and $h_y^v$ as the normalized sample in $\mathcal{I}_y^v$ that is least similar to $\mu_y^v$.
During training, after each mini-batch, the prototypes are updated by:
\begin{equation}
\mu_y^{v}
\leftarrow
\operatorname{Norm}
\left(
\eta\mu_y^{v}
+
(1-\eta)\,\overline{z}_y^{v}
\right),
\label{eq:prototype_update}
\end{equation}
where $\overline{z}_y^{v}$ is the mean of the identity representations $\bar{f}$ of identity $y$ under view $v$ in the current mini-batch, and $\eta\in[0,1)$ is the momentum coefficient.
$h_y^v$ is updated in the same way using the hardest sample in the mini-batch.
To pull each feature toward the prototypes of its own identity and push it away from those of other identities, we define a prototype anchor loss:
\begin{equation}
\mathcal{L}_{anc}(x)
=
-\frac{1}{2}
\sum_{\mathcal{K}\in\{\mu,h\}}
\frac{1}{|\mathcal{K}_y|}
\sum_{k\in\mathcal{K}_y}
\log
\frac{
\exp(x^{\top}k/\tau)
}{
\sum_{k'\in\mathcal{K}}
\exp(x^{\top}k'/\tau)
},
\label{eq:anchor_loss}
\end{equation}
where $x$ is the $L_2$-normalized feature of identity $y$, $\mathcal{K}\in\{\mu,h\}$ is the set of mean (or hard) prototypes of all identities under both views, $\mathcal{K}_y=\{k_y^{A},k_y^{G}\}$ contains the aerial and ground prototypes of identity $y$ in $\mathcal{K}$, and $\tau$ is the temperature.

\par\noindent\textbf{Spherical Flow Matching.}
Taking aerial-to-ground transport as an example, we define the source endpoint as
$x_0=\bar{f}$ of an aerial sample, and the target endpoint as the same-identity ground prototype $x_1=\mu_y^G$.
Given these two endpoints, we construct a continuous path on the hypersphere using spherical linear interpolation.
The angular distance between the two endpoints is computed as $\omega=\arccos(x_0^{\top}x_1)$.
For a time step $t\in[0,1]$, the intermediate state is defined as:
\begin{equation}
x_t
=
\frac{\sin((1-t)\omega)}{\sin\omega}x_0
+
\frac{\sin(t\omega)}{\sin\omega}x_1.
\label{eq:spherical_path}
\end{equation}
As $t$ increases from $0$ to $1$, $x_t$ moves from the source view toward the target view along the shortest geodesic on the hypersphere.
At each iteration, we randomly sample $t\sim\mathcal{U}(0,1)$.
The target tangent velocity at $x_t$ is defined as:
\begin{equation}
u_t^*
=
\frac{
\operatorname{Log}_{x_t}(x_1)
}{
1-t
},
\label{eq:target_tangent_velocity}
\end{equation}
where $\operatorname{Log}_{x_t}(x_1)$ is the
Riemannian logarithmic map on the unit hypersphere, defined as:
\begin{equation}
\operatorname{Log}_{x_t}(x_1)
=
\frac{\theta_t}{\sin\theta_t}
\left(
x_1-\cos\theta_t\,x_t
\right),
\label{eq:spherical_log_map}
\end{equation}
where $\theta_t=\arccos\left(x_t^\top x_1\right)$ is the angular distance between $x_t$ and $x_1$.
Here, we use a view-conditioned velocity network
$\psi_{\theta}(x_t,t,e_{A\rightarrow G},x_0)$
to predict the velocity field, where $e_{A\rightarrow G}$ is a learnable
embedding indicating the aerial-to-ground transport direction, and the source $x_0$ is provided as an additional condition.
To ensure that the predicted velocity lies in the tangent space of the hypersphere, we project it by $\Pi_{x}(a)=a-(a^{\top}x)x$.
The spherical flow matching loss is then defined as:
\begin{equation}
\mathcal{L}_{fm}
=
\mathbb{E}_{i,t}
\left[
\left\|
\Pi_{x_t}
\left(
\psi_{\theta}(x_t,t,e_{A\rightarrow G},x_0)
\right)
-
\operatorname{sg}(u_t^*)
\right\|_2^2
\right],
\label{eq:fm_loss}
\end{equation}
where $\mathbb{E}_{i,t}$ denotes the expectation over training samples and sampled time steps, and $\operatorname{sg}(\cdot)$ is the stop-gradient operator.
Since the gradient flows into the encoder through $x_0$, the spherical flow-matching loss $\mathcal{L}_{fm}$ also optimizes the source representation, encouraging $x_0$ to move toward the cross-view prototype of its identity.

\par\noindent\textbf{Progressive Cross-View Positives.}
Instead of aligning the source only with the endpoint, we use the intermediate states of the cross-view path as progressive positives.
For each source, we independently sample $t'\sim\mathcal{U}(0,1)$ and obtain $x_{t'}$ by Eq.~\eqref{eq:spherical_path}.
The positive feature is constructed as:
\begin{equation}
\tilde{x}
=
\operatorname{Norm}
\left(
x_0
+
\operatorname{sg}(x_{t'}-x_0)
\right),
\label{eq:path_positive}
\end{equation}
Its forward value equals the path state $x_{t'}$, since the stop-gradient term cancels $x_0$; while in the backward pass, the gradient of $\tilde{x}$ is directly passed to $x_0$ (\emph{i.e.}, a straight-through estimator). Thus, $\tilde{x}$ lies on the path toward the target view, and its supervision optimizes the source representation.
$\tilde{x}$ is supervised as a sample of identity $y$ in the target view:
\begin{equation}
\mathcal{L}_{pos}
=
\lambda_{id}\operatorname{CE}\!\left(C_{\bar{f}}(\tilde{x}),y\right)
+
\mathcal{L}_{anc}(\tilde{x}),
\label{eq:positive_loss}
\end{equation}
where $C_{\bar{f}}(\cdot)$ is the identity classifier applied to $\bar{f}$. Note that $\tilde{x}$ is only used for supervision, and is not used to update the prototype bank in Eq.~\eqref{eq:prototype_update}, so that the prototypes are computed from real samples only.
The ground-to-aerial process is defined symmetrically by exchanging $A$ and $G$.
The loss for CFM is defined as:
\begin{equation}
\mathcal{L}_{cfm}
=
\mathcal{L}_{fm}
+
\mathcal{L}_{pos}
+
\lambda_{anc}\mathcal{L}_{anc}(\bar{f}).
\label{eq:cfm_loss}
\end{equation}
\subsection{Loss Functions}
As shown in Fig.~\ref{fig:pipeline}, our overall training loss comprises three components: the global ReID loss, the DFP loss, and the CFM loss.
Specifically, $\mathcal{L}_{g}$ jointly supervises the purified identity-slot feature $f_{\text{slot}}^{\text{id}}$ and the class token $\hat{f}$.
Each branch uses a label-smoothed cross-entropy loss~\cite{szegedy2016inception} and a soft-margin hard-mining triplet loss~\cite{cheng2016tripletreid}:
\begin{equation}
\mathcal{L}_{g}
=
\lambda_{id}
\left(
\mathcal{L}_{id}^{\text{slot}}
+
\mathcal{L}_{id}^{\text{cls}}
\right)
+
\lambda_{tri}
\left(
\mathcal{L}_{tri}^{\text{slot}}
+
\mathcal{L}_{tri}^{\text{cls}}
\right).
\label{eq:global_loss}
\end{equation}
Finally, the total loss for our framework can be defined as:
\begin{equation}
\mathcal{L}_{total}
=
\mathcal{L}_{g}
+
\lambda_{dfp}\mathcal{L}_{dfp}
+
\mathcal{L}_{cfm}.
\label{eq:total_loss}
\end{equation}
During inference, only the class token $\hat{f}$ is used for retrieval, so neither DFP nor CFM introduces extra inference cost.
%
\begin{center}
\begin{minipage}{\columnwidth}
\centering
\footnotesize
\renewcommand\arraystretch{1.15}
\setlength\tabcolsep{4pt}
\resizebox{0.94\textwidth}{!}{
\begin{tabular}{ccccc}
\noalign{\hrule height 1pt}
{\multirow{2}{*}{Methods}} & \multicolumn{2}{c}{A$\rightarrow$G} & \multicolumn{2}{c}{G$\rightarrow$A} \\
\cline{2-5}
& R-1 & mAP & R-1 & mAP \\
\hline BoT~\cite{luo2019bot} & 70.01 & 55.47 & 71.20 & 58.83 \\
SBS~\cite{he2023fastreid} & 73.54 & 59.77 & 73.70 & 62.27 \\
ViT~\cite{dosovitskiy2021vit} & 81.28 & 72.38 & 82.64 & 73.35 \\
TransReID~\cite{he2021transreid} & 81.33 & 73.23 & 84.10 & 75.71 \\
CLIP-ReID~\cite{li2023clipreid} & 82.59 & 75.68 & 85.68 & 78.51 \\
\hline Explain~\cite{nguyen2023aerialground} & 81.47 & 72.61 & 82.85 & 73.39 \\
VDT~\cite{zhang2024vdt} & 82.91 & 74.44 & 86.59 & 78.57 \\
DTST~\cite{wang2025dtst} & 83.48 & 74.51 & 84.10 & 76.05 \\
SeCap~\cite{wang2025secap} & 84.03 & 76.16 & 87.01 & 78.34 \\
SD-ReID~\cite{wang2026sdreid} & 85.16 & 75.40 & 85.97 & 77.02 \\
LATex~\cite{hu2026latex} & 84.41 & 75.85 & \underline{88.88} & 79.19 \\
VIF~\cite{khalid2025vif} & 83.75 & 75.22 & 87.32 & 79.19 \\
GSAlign~\cite{li2025gsalign} & 83.75 & 75.01 & 84.10 & 77.73 \\
SVPR-ReID~\cite{zheng2026svpr} & \underline{85.34} & \underline{77.85} & 87.32 & \underline{80.55} \\
\rowcolor[gray]{0.92} \textbf{Flow-ReID (Ours)} & \textbf{86.14} & \textbf{79.30} & \textbf{89.00} & \textbf{82.86} \\
\noalign{\hrule height 1pt}
\end{tabular}}
\captionof{table}{Comparison with different methods on AGReID.v1.}
\label{tab:agreidv1_sota}
\end{minipage}
\end{center}
\begin{table*}[!t]
\centering
\setcounter{table}{1}
\begingroup
\scriptsize
\renewcommand\arraystretch{1.10}
\setlength\tabcolsep{3.0pt}
\resizebox{0.96\textwidth}{!}{%
\begin{tabular}{@{}c*{16}{c}@{}}
\noalign{\hrule height 1pt}
\multirow{3}{*}{\makebox[1.34cm][c]{Methods}} & \multicolumn{8}{c}{AGReID.v2} & \multicolumn{8}{c}{CARGO} \\
\cline{2-17}
& \multicolumn{2}{c}{A$\rightarrow$C} & \multicolumn{2}{c}{A$\rightarrow$W}
& \multicolumn{2}{c}{C$\rightarrow$A} & \multicolumn{2}{c}{W$\rightarrow$A}
& \multicolumn{2}{c}{ALL} & \multicolumn{2}{c}{A$\leftrightarrow$G}
& \multicolumn{2}{c}{G$\leftrightarrow$G} & \multicolumn{2}{c}{A$\leftrightarrow$A} \\
\cline{2-17}
& R1 & mAP & R1 & mAP & R1 & mAP & R1 & mAP & R1 & mAP & R1 & mAP & R1 & mAP & R1 & mAP \\
\hline MGN~\cite{wang2018mgn} & 82.09 & 70.17 & 88.14 & 78.66 & 84.21 & 72.41 & 84.06 & 73.73 & 54.81 & 49.08 & 31.87 & 33.47 & 83.93 & 71.05 & 65.00 & 52.96 \\
BoT~\cite{luo2019bot} & 80.73 & 71.49 & 86.06 & 75.98 & 79.46 & 69.67 & 82.69 & 72.41 & 54.81 & 46.49 & 36.25 & 32.56 & 77.68 & 66.47 & 65.00 & 49.79 \\
SBS~\cite{he2023fastreid} & 81.96 & 72.04 & 88.14 & 78.94 & 84.10 & 73.89 & 84.66 & 75.01 & 50.32 & 43.09 & 31.25 & 29.00 & 72.31 & 62.99 & 67.50 & 49.73 \\
\hline ViT~\cite{dosovitskiy2021vit} & 85.40 & 77.03 & 89.77 & 80.48 & 84.65 & 75.90 & 84.27 & 76.59 & 61.54 & 53.54 & 43.13 & 40.11 & 82.14 & 71.34 & 80.00 & 64.47 \\
TransReID~\cite{he2021transreid} & 88.00 & 81.40 & 90.40 & 84.50 & 87.60 & 80.10 & 87.70 & 81.10 & \textbf{73.70} & 64.70 & 64.40 & 55.90 & 85.70 & 77.90 & \textbf{85.00} & \textbf{71.80} \\
FusionReID~\cite{wang2025fusionreid} & 86.70 & 80.70 & 89.70 & 84.20 & 87.90 & 80.00 & 86.50 & 80.90 & 67.90 & 61.50 & 48.30 & 53.10 & 85.70 & 79.40 & 80.00 & 69.30 \\
CLIP-ReID~\cite{li2023clipreid} & 85.36 & 79.79 & 89.14 & 84.23 & 85.64 & 79.08 & 86.50 & 79.55 & 68.27 & 64.25 & 55.62 & 53.83 & 84.82 & 80.80 & 75.00 & 65.42 \\
\hline VDT~\cite{zhang2024vdt} & 86.46 & 79.13 & 90.00 & 82.21 & 86.14 & 78.12 & 85.26 & 78.52 & 64.10 & 55.20 & 48.12 & 42.76 & 82.14 & 71.59 & \underline{82.50} & 66.83 \\
DTST~\cite{wang2025dtst} & - & - & - & - & - & - & - & - & 64.42 & 55.73 & 50.63 & 43.39 & 78.57 & 72.40 & 80.00 & 63.31 \\
SeCap~\cite{wang2025secap} & 88.12 & 80.84 & 91.44 & 84.01 & 88.24 & 79.99 & 87.56 & 80.15 & 68.59 & 60.19 & 69.43 & 58.94 & \underline{86.61} & 75.42 & 80.00 & 68.08 \\
SD-ReID~\cite{wang2026sdreid} & 87.04 & 80.61 & 90.86 & 84.06 & 86.74 & 79.24 & 86.79 & 80.12 & 65.06 & 57.47 & 53.12 & 46.44 & 81.25 & 74.08 & \underline{82.50} & 67.70 \\
LATex~\cite{hu2026latex} & 87.18 & 79.92 & 90.09 & 83.50 & 85.86 & 79.07 & 87.52 & 80.93 & 66.99 & 58.59 & 54.37 & 49.57 & 84.82 & 75.30 & 70.00 & 57.76 \\
ViSA~\cite{zhang2026visa} & \textbf{89.43} & \underline{83.61} & \underline{91.63} & \underline{85.99} & \underline{88.57} & \underline{82.32} & \underline{89.23} & \underline{83.10} & 70.51 & \underline{65.46} & \textbf{71.28} & \underline{69.00} & \textbf{88.39} & \textbf{83.90} & \underline{82.50} & 67.78 \\
\rowcolor{TableHighlight} \textbf{Flow-ReID (Ours)} & \underline{88.95} & \textbf{84.48} & \textbf{91.94} & \textbf{87.97} & \textbf{89.29} & \textbf{83.80} & \textbf{90.70} & \textbf{85.44} & \underline{73.40} & \textbf{68.44} & \underline{70.21} & \textbf{70.49} & \underline{86.61} & \underline{81.26} & 75.00 & \underline{70.81} \\
\noalign{\hrule height 1pt}
\end{tabular}}
\endgroup
\caption{Comparison with different methods on AGReID.v2 and CARGO.}
\label{tab:v2_cargo_sota}
\label{tab:agreidv2_sota}
\label{tab:cargo_sota}
\end{table*}
\section{Experiments}
\label{sec:exp}
\subsection{Experimental Setup}
\par\noindent\textbf{Datasets and Evaluation Protocols.}
To fully evaluate the performance of our framework, we conduct experiments on four public AGPReID benchmarks, including three real-world datasets and one synthetic dataset.
More specifically, AGReID.v1~\cite{nguyen2023aerialground} comprises 21,983 images of 388 identities captured by one aerial camera and one ground camera.
AGReID.v2~\cite{nguyen2024agreidv2} is a large-scale real-world dataset
comprises 100,502 images of 1,615 identities collected by UAV, CCTV, and wearable cameras.
LAGPeR~\cite{wang2025secap} contains 63,841 images of 4,231 identities collected by fourteen ground cameras and seven aerial cameras.
CARGO~\cite{zhang2024vdt} is a synthetic dataset containing 108,563 images of 5,000 identities captured by eight ground cameras and five aerial cameras.
Following the standard evaluation protocol, we adopt mean Average Precision (mAP) and Cumulative Matching Characteristic (CMC) at Rank-1 as evaluation metrics.
%

\par\noindent\textbf{Implementation Details.}
Our proposed framework is implemented using PyTorch and trained on an NVIDIA A100 GPU.
We employ the pre-trained ViT-B/16 of CLIP~\cite{radford2021clip} as the visual encoder.
All input images are resized to $256\times128$.
For data augmentation, we employ random horizontal flipping, random cropping, and random erasing~\cite{zhong2020randomerasing}.
Each mini-batch contains 64 images, with 16 identities sampled per batch and 4 images sampled for each identity.
%
DFP uses a single refinement iteration with $\lambda_{b}=0.5$, $\lambda_{f}=0.15$, $\lambda_{view}=1.0$, and $\lambda_{orth}=0.2$.
We set $\lambda_{id}=0.25$, $\lambda_{tri}=1.0$, $\lambda_{dfp}=0.05$, and $\lambda_{anc}=1.0$.
For the prototype bank, the momentum $\eta$ and the temperature $\tau$ are set to 0.1 and 0.05, respectively.
The progressive positives are used from the 5th epoch.
We use the Adam optimizer~\cite{kingma2015adam} to train the model with an initial learning rate of $5\times10^{-6}$, and the learning rate of the velocity network is 100 times larger.
The learning rate is linearly warmed up in the first 10 epochs and decayed by a factor of 0.1 at the 30th, 50th, and 80th epochs.
We set the total number of training epochs to 120, and all results are averaged over five random seeds.
CFM is used only during training.
For the three-view AGReID.v2 dataset, we use a view-independent identity
prototype as the unified CFM target for UAV, CCTV, and wearable-camera
samples.
\subsection{Performance Comparison}
\par\noindent\textbf{On AGReID.v1.}
As shown in Tab.~\ref{tab:agreidv1_sota}, we compare our method with state-of-the-art methods on AGReID.v1.
Our method achieves the best performance under both A$\rightarrow$G and G$\rightarrow$A protocols.
Specifically, compared with SVPR-ReID, our method improves Rank-1 and mAP by 0.80\% and 1.45\% on the A$\rightarrow$G protocol.
On the G$\rightarrow$A protocol, the improvements further reach 1.68\% and 2.31\% in Rank-1 and mAP.
These gains verify the effectiveness of our method.
\par\noindent\textbf{On AGReID.v2.}
As shown in Tab.~\ref{tab:agreidv2_sota}, our method achieves competitive performance across all four protocols on AGReID.v2.
Compared with ViSA, our method improves mAP by 0.87\% on the A$\rightarrow$C protocol, and improves Rank-1 and mAP by 0.31\% and 1.98\% on A$\rightarrow$W, by 0.72\% and 1.48\% on C$\rightarrow$A, and by 1.47\% and 2.34\% on W$\rightarrow$A.
These results verify the effectiveness of combining purified identity cues with identity-preserving cross-view feature transport.
\par\noindent\textbf{On LAGPeR.}
As shown in Tab.~\ref{tab:lagper_sota}, our method achieves the best results across all three evaluation protocols on LAGPeR.
It performs better on the mixed G$\rightarrow$A$+$G setting.
Compared with ViSA, our method improves Rank-1 and mAP by 2.37\% and 1.52\% on A$\rightarrow$G, by 3.38\% and 1.76\% on G$\rightarrow$A, and by 6.68\% and 4.54\% on G$\rightarrow$A$+$G.
These results show consistent gains in real-world cross-view retrieval scenarios.
\par\noindent\textbf{On CARGO.}
To verify the generalization, we compare our method with other works on the synthetic CARGO dataset.
As shown in Tab.~\ref{tab:cargo_sota}, our method achieves the best mAP under the ALL setting on CARGO.
Compared with ViSA, our method improves Rank-1 and mAP by 2.89\% and 2.98\%, respectively.
In addition, on A$\leftrightarrow$G, our method improves mAP by 1.49\% over ViSA.
\begin{center}
\begin{minipage}{\columnwidth}
\centering
\renewcommand\arraystretch{1.15}
\setlength\tabcolsep{3pt}
\resizebox{\columnwidth}{!}{
\begin{tabular}{ccccccc}
\noalign{\hrule height 1pt}
\multirow{2}{*}{Methods} & \multicolumn{2}{c}{A$\rightarrow$G} & \multicolumn{2}{c}{G$\rightarrow$A} & \multicolumn{2}{c}{G$\rightarrow$A+G} \\
\cline{2-7}
& R-1 & mAP & R-1 & mAP & R-1 & mAP \\
\hline ViT~\cite{dosovitskiy2021vit} & 38.67 & 27.25 & 32.04 & 30.69 & 18.88 & 15.31 \\
TransReID~\cite{he2021transreid} & 38.80 & 28.80 & 33.00 & 32.10 & 22.90 & 18.80 \\
CLIP-ReID~\cite{li2023clipreid} & 24.40 & 17.60 & 21.30 & 20.10 & 12.30 & 10.20 \\
MIP~\cite{wu2025mip} & 39.30 & 29.30 & 33.90 & 32.60 & 21.00 & 17.30 \\
\hline Explain~\cite{nguyen2023aerialground} & 40.48 & 28.89 & 32.96 & 31.91 & 22.33 & 18.91 \\
VDT~\cite{zhang2024vdt} & 40.15 & 28.97 & 33.55 & 31.91 & 19.50 & 16.45 \\
SeCap~\cite{wang2025secap} & \underline{41.79} & 30.37 & \underline{35.26} & 33.42 & 24.39 & 19.24 \\
SD-ReID~\cite{wang2026sdreid} & 40.15 & 29.72 & 34.47 & 32.86 & 22.85 & 18.88 \\
ViSA~\cite{zhang2026visa} & 41.37 & \underline{30.42} & 35.06 & \underline{33.59} & \underline{25.61} & \underline{20.31} \\
\rowcolor[gray]{0.92} \textbf{Flow-ReID (Ours)} & \textbf{43.74} & \textbf{31.94} & \textbf{38.44} & \textbf{35.35} & \textbf{32.29} & \textbf{24.85} \\
\noalign{\hrule height 1pt}
\end{tabular}}
\captionof{table}{Comparison with different methods on LAGPeR.}
\label{tab:lagper_sota}
\end{minipage}
\end{center}
\begin{figure*}[!t]
\centering
\includegraphics[width=0.83\textwidth]{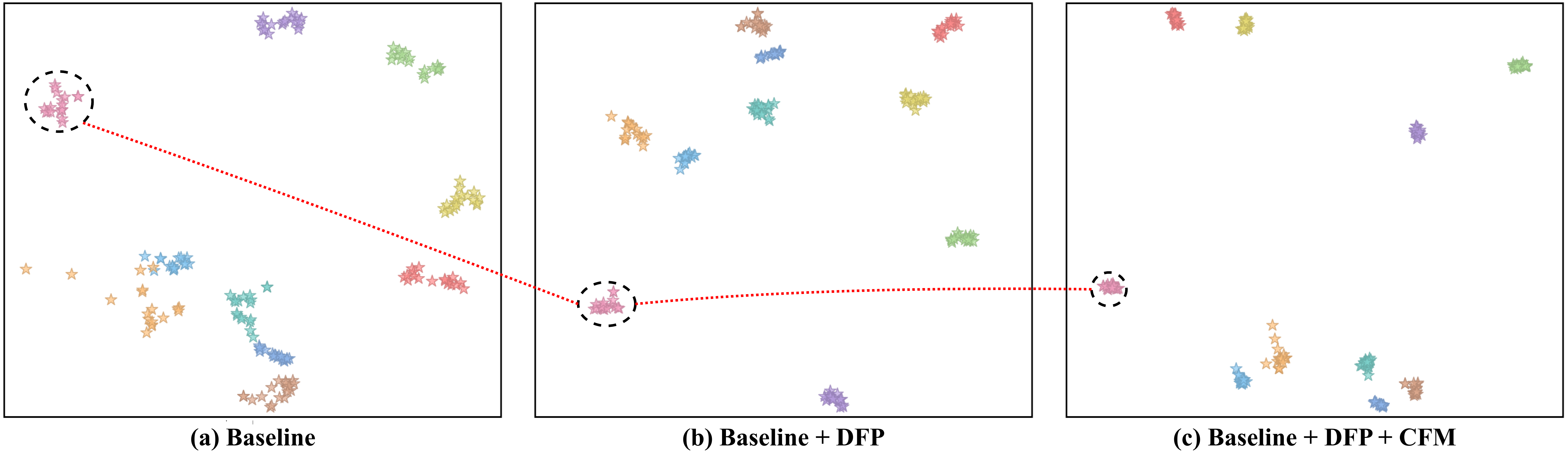}
\caption{Feature distributions with t-SNE~\cite{van2008visualizing}. Different colors represent different identities.}
\label{fig:visualization_feature}
\end{figure*}
\subsection{Ablation Study}
We conduct ablation studies on AGReID.v1 to validate the effectiveness of each component.
\par\noindent\textbf{Effect of Key Components.}
Tab.~\ref{tab:ablation_key} shows the performance comparison with key components.
Compared with Model A, Model B improves the mAP from 77.70\% to 78.18\% for A$\rightarrow$G and from 80.92\% to 81.69\% for G$\rightarrow$A, demonstrating the effectiveness of DFP.
Model C, which introduces CFM alone, raises the mAP to 78.30\% and 82.42\%, respectively.
After introducing both DFP and CFM, Model D achieves the best results with 79.30\% and 82.86\% mAP, indicating that DFP and CFM are complementary.
\par\noindent\textbf{Effect of DFP.}
Tab.~\ref{tab:dfp_ablation} shows the contributions of the identity, background, and view slots in DFP.
Without the view slot, Model A achieves 78.48\% and 82.13\% mAP.
Model B removes the background slot, resulting in 79.14\% and 82.36\% mAP.
Removing the view slot causes the largest mAP drops, while removing the background slot degrades both protocols, especially G$\rightarrow$A.
Removing the frequency prior (Model C) reduces the mAP to 79.28\% and 82.58\%.
\setcounter{table}{2}
\begin{center}
\begin{minipage}{\columnwidth}
\centering
\footnotesize
\renewcommand\arraystretch{1.15}
\setlength\tabcolsep{4pt}
\begin{tabular}{c|ccc|cc|cc}
\noalign{\hrule height 1pt}
  & \multicolumn{3}{c|}{Methods}
  & \multicolumn{2}{c|}{A$\rightarrow$G}
  & \multicolumn{2}{c}{G$\rightarrow$A} \\
\cline{2-8}
  & CLIP & DFP & CFM & R-1 & mAP & R-1 & mAP \\
\hline A & \ding{51} & \ding{53} & \ding{53} & 84.53 & 77.70 & 87.63 & 80.92 \\
B & \ding{51} & \ding{51} & \ding{53} & 84.56 & 78.18 & 88.15 & 81.69 \\
C & \ding{51} & \ding{53} & \ding{51} & \underline{85.65} & \underline{78.30} & \underline{88.98} & \underline{82.42} \\
\rowcolor[gray]{0.92} \textbf{D} & \ding{51} & \ding{51} & \ding{51} & \textbf{86.14} & \textbf{79.30} & \textbf{89.00} & \textbf{82.86} \\
\noalign{\hrule height 1pt}
\end{tabular}
\setcounter{table}{3}
\captionof{table}{Performance comparison with key components.}
\label{tab:ablation_key}
\end{minipage}
\end{center}
\begin{center}
\begin{minipage}{\columnwidth}
\centering
\footnotesize
\renewcommand\arraystretch{1.15}
\setlength\tabcolsep{3.3pt}
\begin{tabular}{c|cccc|cc|cc}
\noalign{\hrule height 1pt}
& \multicolumn{4}{c|}{Methods}
& \multicolumn{2}{c|}{A$\rightarrow$G}
& \multicolumn{2}{c}{G$\rightarrow$A} \\
\cline{2-9}
& ID & BG & View & Freq & R-1 & mAP & R-1 & mAP \\
\hline A & \ding{51} & \ding{51} & \ding{53} & \ding{51} & 85.84 & 78.48 & 88.68 & 82.13 \\
B & \ding{51} & \ding{53} & \ding{51} & -- & 86.00 & 79.14 & 88.70 & 82.36 \\
C & \ding{51} & \ding{51} & \ding{51} & \ding{53} & \underline{86.12} & \underline{79.28} & \underline{88.80} & \underline{82.58} \\
\rowcolor[gray]{0.92} \textbf{D} & \ding{51} & \ding{51} & \ding{51} & \ding{51} & \textbf{86.14} & \textbf{79.30} & \textbf{89.00} & \textbf{82.86} \\
\noalign{\hrule height 1pt}
\end{tabular}
\captionof{table}{Component ablation of DFP on AGReID.v1.}
\label{tab:dfp_ablation}
\end{minipage}
\end{center}
\begin{center}
\begin{minipage}{\columnwidth}
\centering
\footnotesize
\renewcommand\arraystretch{1.15}
\setlength\tabcolsep{3.3pt}
\begin{tabular}{l|cc|cc}
\noalign{\hrule height 1pt}
\multirow{2}{*}{Objective}
& \multicolumn{2}{c|}{A$\rightarrow$G}
& \multicolumn{2}{c}{G$\rightarrow$A} \\
\cline{2-5}
& R-1 & mAP & R-1 & mAP \\
\hline One-step Alignment & 85.71 & 78.73 & 88.57 & 82.04 \\
w/o $\mathcal{L}_{fm}$ & \textbf{86.14} & \underline{79.00} & \underline{88.90} & \underline{82.12} \\
\rowcolor[gray]{0.92} \textbf{Full CFM} & \textbf{86.14} & \textbf{79.30} & \textbf{89.00} & \textbf{82.86} \\
\noalign{\hrule height 1pt}
\end{tabular}
\captionof{table}{Ablation of CFM on AGReID.v1.}
\label{tab:fm_loss}
\end{minipage}
\end{center}

\begin{center}
\begin{minipage}{\columnwidth}
\centering
\footnotesize
\renewcommand\arraystretch{1.15}
\setlength\tabcolsep{4pt}
\begin{tabular}{l|cc|cc}
\noalign{\hrule height 1pt}
\multirow{2}{*}{Geometry}
& \multicolumn{2}{c|}{A$\rightarrow$G}
& \multicolumn{2}{c}{G$\rightarrow$A} \\
\cline{2-5}
& R-1 & mAP & R-1 & mAP \\
\hline Euclidean & \underline{86.02} & \underline{79.12} & \underline{88.85} & \underline{82.19} \\
\rowcolor[gray]{0.92} \textbf{Spherical} & \textbf{86.14} & \textbf{79.30} & \textbf{89.00} & \textbf{82.86} \\
\noalign{\hrule height 1pt}
\end{tabular}
\captionof{table}{Euclidean vs.\ Spherical alignment on AGReID.v1.}
\label{tab:spherical_geometry}
\end{minipage}
\end{center}

\noindent\textbf{Effect of CFM.}
As shown in Tab.~\ref{tab:fm_loss}, direct one-step alignment, which provides only endpoint supervision, obtains 78.73\% and 82.04\% mAP for A$\rightarrow$G and G$\rightarrow$A, respectively.
Using the intermediate states of the cross-view path as positives improves the mAP to 79.00\% and 82.12\% without $\mathcal{L}_{fm}$, and to 79.30\% and 82.86\% with the full CFM.
These results demonstrate that progressive alignment along the cross-view path is more effective than endpoint alignment, and the tangent velocity supervision of $\mathcal{L}_{fm}$ brings consistent gains under both protocols.
Tab.~\ref{tab:spherical_geometry} further compares different transport geometries.
Compared with the Euclidean path, the spherical path improves the mAP from 79.12\% to 79.30\% on A$\rightarrow$G and from 82.19\% to 82.86\% on G$\rightarrow$A.
It indicates that the geodesic path better preserves the geometry of $L_2$-normalized features.
\begin{figure}[!t]
\centering
\includegraphics[width=\linewidth]{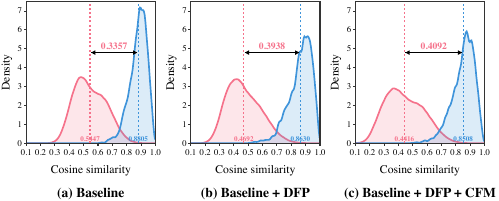}
\caption{Visualization of the cosine similarity distribution.}
\label{fig:similarity_distribution}
\vspace{-4mm}
\end{figure}
\subsection{Visualization Analysis}
\par\noindent\textbf{Feature Distributions.}
In Fig.~\ref{fig:visualization_feature}, we visualize the feature distributions with different modules.
Comparing Fig.~\ref{fig:visualization_feature}(a) and Fig.~\ref{fig:visualization_feature}(b), DFP produces more compact intra-identity clusters by suppressing view-related and background distractions.
After introducing CFM, the distances between different identities are enlarged, as shown in Fig.~\ref{fig:visualization_feature}(c), resulting in more discriminative feature distributions.
\par\noindent\textbf{Cosine Similarity Distributions.}
Fig.~\ref{fig:similarity_distribution} presents the cosine similarity distributions.
Compared with the baseline, introducing DFP enlarges the gap between the mean similarities of positive and negative pairs from 0.3357 to 0.3938, as shown in Fig.~\ref{fig:similarity_distribution}(a) and Fig.~\ref{fig:similarity_distribution}(b).
After introducing CFM, the gap increases to 0.4092 in Fig.~\ref{fig:similarity_distribution}(c), indicating that our method better separates positive and negative pairs across views.
\section{Conclusion}
In this paper, we present Flow-ReID, a cross-view spherical flow matching framework for AGPReID.
Specifically, we propose DFP to separate identity, background, and view semantics, thereby producing reliable identity representations under severe viewpoint changes.
Then, we reformulate the cross-view alignment as a continuous feature transport process.
It uses same-identity prototypes as stable transport targets and learns a view-conditioned tangent velocity field to progressively align cross-view representations along spherical paths.
Extensive experiments on four public AGPReID benchmarks demonstrate the effectiveness of our method.
%

\bibliography{aaai2027}

@inproceedings{wang2025dtst,
  title={Dynamic Token Selective Transformer for Aerial-Ground Person Re-Identification},
  author={Wang, Yuhai and Pishgar, Maryam},
  booktitle={ICME},
  pages={1--6},
  year={2025},
  doi={10.1109/ICME59968.2025.11210054}
}

@INPROCEEDINGS{wang2025secap,
  author={Wang, Shining and Wang, Yunlong and Wu, Ruiqi and Jiao, Bingliang and Wang, Wenxuan and Wang, Peng},
  booktitle={CVPR}, 
  title={SeCap: Self-Calibrating and Adaptive Prompts for Cross-View Person Re-Identification in Aerial-Ground Networks}, 
  year={2025},
  pages={22119--22128},
  doi={10.1109/CVPR52734.2025.02060}}

@inproceedings{wang2025idea,
  title={IDEA: Inverted Text with Cooperative Deformable Aggregation for Multi-Modal Object Re-Identification},
  author={Wang, Yuhao and Lv, Yongfeng and Zhang, Pingping and Lu, Huchuan},
  booktitle={CVPR},
  pages={29701--29710},
  year={2025}
}

@INPROCEEDINGS{nguyen2023aerialground,
  author={Nguyen, Huy and Nguyen, Kien and Sridharan, Sridha and Fookes, Clinton},
  booktitle={ICME}, 
  title={Aerial-Ground Person Re-ID}, 
  year={2023},
  pages={2585--2590},
  doi={10.1109/ICME55011.2023.00440}}

@ARTICLE{nguyen2024agreidv2,
  author={Nguyen, Huy and Nguyen, Kien and Sridharan, Sridha and Fookes, Clinton},
  journal={IEEE TIFS}, 
  title={AG-ReID.v2: Bridging Aerial and Ground Views for Person Re-Identification}, 
  year={2024},
  volume={19},
  pages={2896--2908},
  doi={10.1109/TIFS.2024.3353078}}

@InProceedings{zhang2024vdt,
    author    = {Zhang, Quan and Wang, Lei and Patel, Vishal M. and Xie, Xiaohua and Lai, Jian-Huang},
    title     = {View-Decoupled Transformer for Person Re-Identification under Aerial-Ground Camera Network},
    booktitle = {CVPR},
    pages     = {22000--22009},
    year      = {2024}
}

@InProceedings{shi2026vision,
    author    = {Shi, Cheng and Yu, Yizhou and Yang, Sibei},
    title     = {Vision Transformers Need More Than Registers},
    booktitle = {CVPR},
    month     = {June},
    year      = {2026},
    pages     = {26328--26337}
}

@InProceedings{khalid2025vif,
    author    = {Khalid, Wajahat and Liu, Bin and Li, Xulin and Waqas, Muhammad and Afgan, Muhammad Sher},
    title     = {Bridging the Sky and Ground: Towards View-Invariant Feature Learning for Aerial-Ground Person Re-Identification},
    booktitle = {ICCV},
    month     = {October},
    year      = {2025},
    pages     = {9749--9758}
}

@INPROCEEDINGS{zhang2026visa,
  author={Quan Zhang and Zeqiang Cai and Peiming Zhao and Jingze Wu and Cailun Wu and Hongbo Chen and Jianhuang Lai},
  booktitle={CVPR}, 
  title={View-Aware Semantic Alignment for Aerial-Ground Person Re-Identification}, 
  pages={4383--4392},
  year={2026}
}

@ARTICLE{wu2025mip,
  author={Wu, Ruiqi and Jiao, Bingliang and Liu, Meng and Wang, Shining and Wang, Wenxuan and Wang, Peng},
  journal={IEEE TCSVT}, 
  title={Enhancing Visible-Infrared Person Re-Identification With Modality- and Instance-Aware Adaptation Learning}, 
  year={2025},
  volume={35},
  number={8},
  pages={8086--8103},
  doi={10.1109/TCSVT.2025.3560118}}

@inproceedings{he2023fastreid,
  title={{FastReID}: A PyTorch Toolbox for General Instance Re-Identification},
  author={He, Lingxiao and Liao, Xingyu and Liu, Wu and Liu, Xinchen and Cheng, Peng and Mei, Tao},
  booktitle={ACM MM},
  pages={9664--9667},
  year={2023}
}

@article{ye2021agw,
  title={Deep Learning for Person Re-Identification: A Survey and Outlook},
  author={Ye, Mang and Shen, Jianbing and Lin, Gaojie and Xiang, Tao and Shao, Ling and Hoi, Steven CH},
  journal={IEEE TPAMI},
  volume={44},
  number={6},
  pages={2872--2893},
  year={2021},
  publisher={IEEE}
}

@inproceedings{zhong2020randomerasing,
  title={Random Erasing Data Augmentation},
  author={Zhong, Zhun and Zheng, Liang and Kang, Guoliang and Li, Shaozi and Yang, Yi},
  booktitle={AAAI},
  volume={34},
  pages={13001--13008},
  year={2020},
  month={Apr.},
  doi={10.1609/aaai.v34i07.7000},
  url={https://ojs.aaai.org/index.php/AAAI/article/view/7000}
}

@inproceedings{kingma2015adam,
  title={Adam: A Method for Stochastic Optimization},
  author={Kingma, Diederik P. and Ba, Jimmy},
  booktitle={ICLR},
  year={2015},
  url={https://arxiv.org/abs/1412.6980}
}

@inproceedings{luo2019bot,
  title={Bag of Tricks and a Strong Baseline for Deep Person Re-Identification},
  author={Luo, Hao and Gu, Youzhi and Liao, Xingyu and Lai, Shenqi and Jiang, Wei},
  booktitle={CVPRW},
  pages={4321--4329},
  year={2019}
}

@INPROCEEDINGS{szegedy2016inception,
  author={Szegedy, Christian and Vanhoucke, Vincent and Ioffe, Sergey and Shlens, Jon and Wojna, Zbigniew},
  booktitle={CVPR}, 
  title={Rethinking the Inception Architecture for Computer Vision}, 
  year={2016},
  pages={2818--2826},
  doi={10.1109/CVPR.2016.308}}

@InProceedings{radford2021clip,
  title =    {Learning Transferable Visual Models From Natural Language Supervision},
  author =       {Radford, Alec and Kim, Jong Wook and Hallacy, Chris and Ramesh, Aditya and Goh, Gabriel and Agarwal, Sandhini and Sastry, Girish and Askell, Amanda and Mishkin, Pamela and Clark, Jack and Krueger, Gretchen and Sutskever, Ilya},
  booktitle =    {ICML},
  pages =    {8748--8763},
  year =    {2021}
}

@inproceedings{li2023clipreid,
  title={CLIP-ReID: Exploiting Vision-Language Model for Image Re-Identification without Concrete Text Labels},
  author={Li, Siyuan and Sun, Li and Li, Qingli},
  booktitle={AAAI},
  volume={37},
  pages={1405--1413},
  year={2023},
  doi={10.1609/aaai.v37i1.25225}
}

@inproceedings{zhang2023g2aps,
  title={Ground-to-Aerial Person Search: Benchmark Dataset and Approach},
  author={Zhang, Shizhou and Yang, Qingchun and Cheng, De and Xing, Yinghui and Liang, Guoqiang and Wang, Peng and Zhang, Yanning},
  booktitle={ACM MM},
  pages={789--799},
  year={2023}
}

@inproceedings{wang2018mgn,
  title={Learning Discriminative Features with Multiple Granularities for Person Re-Identification},
  author={Wang, Guanshuo and Yuan, Yufeng and Chen, Xiong and Li, Jiwei and Zhou, Xi},
  booktitle={ACM MM},
  pages={274--282},
  year={2018}
}

@article{hu2026latex,
  title={{LATex}: Leveraging Attribute-based Text Knowledge for Aerial-Ground Person Re-Identification},
  author={Hu, Xiang and Zhang, Pingping and Wang, Yuhao and Peng, Yizhuang and Lu, Huchuan},
  journal={IEEE TNNLS},
  year={2026}
}

@article{wang2026sdreid,
  title={{SD-ReID}: View-Aware Stable Diffusion for Aerial-Ground Person Re-Identification},
  author={Wang, Yuhao and Hu, Xiang and Wang, Lixin and Zhang, Pingping and Lu, Huchuan},
  journal={IEEE TIP},
  volume={35},
  pages={5686--5697},
  year={2026},
  doi={10.1109/TIP.2026.3694135}
}

@inproceedings{yang2026hihr,
  title={Hierarchical Hyperbolic Representation for Aerial-Ground Person Re-Identification},
  author={Yang, Qiwei},
  booktitle={ECCV},
  pages={612--628},
  year={2026}
}

@inproceedings{he2021transreid,
  title={TransReID: Transformer-Based Object Re-Identification},
  author={He, Shuting and Luo, Hao and Wang, Pichao and Wang, Fan and Li, Hao and Jiang, Wei},
  booktitle={ICCV},
  pages={15013--15022},
  year={2021}
}

@inproceedings{cheng2016tripletreid,
  title={Person Re-Identification by Multi-Channel Parts-Based CNN with Improved Triplet Loss Function},
  author={Cheng, De and Gong, Yihong and Zhou, Sanping and Wang, Jinjun and Zheng, Nanning},
  booktitle={CVPR},
  pages={1335--1344},
  year={2016}
}

@inproceedings{dosovitskiy2021vit,
  title={An Image Is Worth 16x16 Words: Transformers for Image Recognition at Scale},
  author={Dosovitskiy, Alexey and Beyer, Lucas and Kolesnikov, Alexander and Weissenborn, Dirk and Zhai, Xiaohua and Unterthiner, Thomas and Dehghani, Mostafa and Minderer, Matthias and Heigold, Georg and Gelly, Sylvain and Uszkoreit, Jakob and Houlsby, Neil},
  booktitle={ICLR},
  pages={611--631},
  year={2021}
}

@inproceedings{lipman2023flowmatching,
  title={Flow Matching for Generative Modeling},
  author={Lipman, Yaron and Chen, Ricky T. Q. and Ben-Hamu, Heli and Nickel, Maximilian and Le, Matt},
  booktitle={ICLR},
  pages={22698--22725},
  year={2023}
}

@inproceedings{liu2023rectifiedflow,
  title={Flow Straight and Fast: Learning to Generate and Transfer Data with Rectified Flow},
  author={Liu, Xingchao and Gong, Chengyue and Liu, Qiang},
  booktitle={ICLR},
  pages={23666--23698},
  year={2023}
}

@article{tong2024improving,
  title={Improving and generalizing flow-based generative models with minibatch optimal transport},
  author={Tong, Alexander and Fatras, Kilian and Malkin, Nikolay and Huguet, Guillaume and Zhang, Yanlei and Rector-Brooks, Jarrid and Wolf, Guy and Bengio, Yoshua},
  journal={TMLR},
  pages={1--34},
  year={2024}
}

@inproceedings{jiang2026crossmodalflows,
  title={Exploring Cross-Modal Flows for Few-Shot Learning},
  author={Jiang, Ziqi and Wang, Yanghao and Chen, Long},
  booktitle={ICLR},
  year={2026}
}

@article{wang2025fusionreid,
  title={Unity Is Strength: Unifying Convolutional and Transformeral Features for Better Person Re-Identification},
  author={Wang, Yuhao and Zhang, Pingping and Liu, Xuehu and Tu, Zhengzheng and Lu, Huchuan},
  journal={IEEE T-ITS},
  volume={26},
  number={3},
  pages={3713--3723},
  year={2025},
  doi={10.1109/TITS.2024.3521974}
}

@inproceedings{li2025gsalign,
  title={GSAlign: Geometric and Semantic Alignment Network for Aerial-Ground Person Re-Identification},
  author={Li, Qiao and Li, Jie and Zhang, Yukang and Tan, Lei and Chen, Jing and Ji, Jiayi},
  booktitle={NeurIPS},
  volume={38},
  pages={93785--93805},
  year={2025}
}

@inproceedings{zheng2026svpr,
  title={Semantic-Driven Visual Progressive Refinement for Aerial-Ground Person ReID: A Challenging Large-Scale Benchmark},
  author={Zheng, Aihua and Xie, Hao and Wan, Xixi and Wang, Zi and Li, Shihao and Tang, Jin and Luo, Bin},
  booktitle={AAAI},
  volume={40},
  pages={13360--13368},
  year={2026}
}

@inproceedings{zheng2015scalable,
  title={Scalable Person Re-identification: A Benchmark},
  author={Zheng, Liang and Shen, Liyue and Tian, Lu and Wang, Shengjin and Wang, Jingdong and Tian, Qi},
  booktitle={ICCV},
  pages={1116--1124},
  year={2015}
}

@inproceedings{gui2025depthfm,
  title={DepthFM: Fast Generative Monocular Depth Estimation with Flow Matching},
  author={Gui, Ming and Schusterbauer, Johannes and Prestel, Ulrich and Ma, Pingchuan and Kotovenko, Dmytro and Grebenkova, Olga and Baumann, Stefan A. and Hu, Vincent Tao and Ommer, Bjorn},
  booktitle={AAAI},
  volume={39},
  pages={3203--3211},
  year={2025},
  doi={10.1609/aaai.v39i3.32330}
}

@inproceedings{he2026flowcomposer,
  title={FlowComposer: Composable Flows for Compositional Zero-Shot Learning},
  author={He, Zhenqi and Li, Linyi and Chen, Long},
  booktitle={CVPR},
  pages={12396--12404},
  year={2026}
}

@inproceedings{he2026flowcir,
  title={FlowCIR: Semantic Transport via Flow Matching for Zero-Shot Composed Image Retrieval},
  author={He, Zhenqi and Jiang, Ziqi and Liu, Yuanpei and Wang, Yanghao and Wang, Teng and Chen, Long},
  booktitle={ECCV},
  year={2026},
  pages={163--181}
}

@article{chung2014empirical,
  title={Empirical evaluation of gated recurrent neural networks on sequence modeling},
  author={Chung, Junyoung and Gulcehre, Caglar and Cho, KyungHyun and Bengio, Yoshua},
  journal={arXiv:1412.3555},
  year={2014}
}

@article{van2008visualizing,
  title={Visualizing data using t-SNE.},
  author={Van der Maaten, Laurens and Hinton, Geoffrey},
  journal={JMLR},
  pages={2579--2605},
  volume={9},
  number={11},
  year={2008}
}

@inproceedings{chen2024riemannian,
  title     = {Flow Matching on General Geometries},
  author    = {Chen, Ricky T. Q. and Lipman, Yaron},
  booktitle = {ICLR},
  pages={27070--27093},
  year      = {2024}
}

@inproceedings{huo2026paths,
  title={{Paths}: Prompt-aware Spatio-temporal Transformer with Hierarchical Multi-modal Fusion for {RGB}-Event Video Person Re-Identification},
  author={Huo, Yakun and Wang, Yingquan and Liu, Yangyang and Yan, Tianyu and Zhuge, Yunzhi and Zhang, Pingping and Lu, Huchuan},
  booktitle={ACM MM},
  year={2026}
}

@article{wang2026diffreid,
  title={{DiffReID}: Discriminative Diffusion Model for Object Re-Identification},
  author={Wang, Yingquan and Zhang, Pingping and Wang, Dong and Lu, Huchuan},
  journal={IEEE TIP},
  year={2026},
  volume={35}, pages={10773--10784}
}

@article{liu2026mambavreid,
  title={{MambaVReID}: Score-based Ordering State Space Model for Video-Based Person Re-identification},
  author={Liu, Xuehu and Yu, Chenyang and Zhang, Pingping and Chen, Y. and Xiong, S. and Lu, Huchuan},
  journal={IEEE TMM},
  year={2026}
}

@article{liu2026ppl,
  title={Progressive Partial Learning with Spatial-Temporal Regularization for Video-based Person Re-identification},
  author={Liu, Xuehu and Zhang, Pingping and Dai, J. and Chen, Y. and Li, Z. and Xiong, S.},
  journal={ESWA},
  year={2026}
}

@inproceedings{yang2026sasvpreid,
  title={{SAS-VPReID}: A Scale-Adaptive Framework with Shape Priors for Video-based Person Re-Identification at Extreme Far Distances},
  author={Yang, Qiwei and Zhang, Pingping and Wang, Yuhao and Gong, Z.},
  booktitle={WACVW},
  pages={1599--1608},
  year={2026}
}

@inproceedings{hambarde2026vreidxfd,
  title={{VReID-XFD}: Video-based Person Re-identification at Extreme Far Distance Challenge Results},
  author={Hambarde, K. A. and Proen{\c{c}}a, H. and Rashidunnabi, M. and Samale, P. and Yang, Qiwei and Zhang, Pingping and others},
  booktitle={WACVW},
  pages={1625--1634},
  doi={10.1109/WACVW68408.2026.00176},
  year={2026}
}

@inproceedings{wang2026imaginereid,
  title={{ImagineReID}: Make a Diffusion Model Flap Its Generative and Discriminative Wings for Aerial-Ground Person Re-Identification},
  author={Wang, Yuhao and Li, X. and Bo, C. and Zhang, Pingping and Wang, Dong},
  booktitle={PRCV},
  year={2026}
}

@inproceedings{yu2026xreid,
  title={{X-ReID}: Multi-granularity Information Interaction for Video-based Visible-Infrared Person Re-Identification},
  author={Yu, Chenyang and Liu, Xuehu and Zhang, Pingping and Lu, Huchuan},
  booktitle={AAAI},
  year={2026},
  pages={12117--12125}
}

@inproceedings{liu2026signal,
  title={{Signal}: Selective Interaction and Global-local Alignment for Multi-Modal Object Re-Identification},
  author={Liu, Yangyang and Wang, Yuhao and Zhang, Pingping},
  booktitle={AAAI},
  year={2026},
  pages={7359--7367}
}

@inproceedings{nguyen2025agvpreid,
  title={{AG-VPReID} 2025: Aerial-Ground Video-based Person Re-identification Challenge Results},
  author={Nguyen, Kien and Fookes, Clinton and Sridharan, Sridha and Nguyen, Huy and Liu, F. and Liu, Xuehu and Ross, A. and others},
  booktitle={IJCB},
  pages={1--10},
  doi={10.1109/IJCB65343.2025.11410726},
  year={2025}
}

@article{wang2025apc,
  title={What Makes You Unique? Attribute Prompt Composition for Object Re-Identification},
  author={Wang, Yingquan and Zhang, Pingping and Sun, Chong and Wang, Dong and Lu, Huchuan},
  journal={IEEE TCSVT},
  volume={36},
  number={3},
  pages={3173--3184},
  doi={10.1109/TCSVT.2025.3615464},
  year={2026}
}

@inproceedings{wang2025demo,
  title={{DeMo}: Decoupled Feature-Based Mixture of Experts for Multi-Modal Object Re-Identification},
  author={Wang, Yuhao and Liu, Yang and Zheng, Aihua and Zhang, Pingping},
  booktitle={AAAI},
  year={2025},
  pages={8141--8149}
}

@inproceedings{yu2025hpl,
  title={Hierarchical Proxy Learning for Cloth-Changing Person Re-Identification},
  author={Yu, Chenyang and Liu, Xuehu and Dai, J. and Zhang, Pingping and Lu, Huchuan},
  booktitle={ICASSP},
  year={2025},
  pages={1--5}
}

@inproceedings{wang2025mambapro,
  title={{MambaPro}: Multi-Modal Object Re-identification with Mamba Aggregation and Synergistic Prompt},
  author={Wang, Yuhao and Liu, Xuehu and Yan, Tianyu and Liu, Yang and Zheng, Aihua and Zhang, Pingping and Lu, Huchuan},
  booktitle={AAAI},
  year={2025},
  pages={8150--8158}
}

@inproceedings{yu2025climb,
  title={{CLIMB-ReID}: A Hybrid {CLIP}-{Mamba} Framework for Person Re-Identification},
  author={Yu, Chenyang and Liu, Xuehu and Zhu, J. and Wang, Yuhao and Zhang, Pingping and Lu, Huchuan},
  booktitle={AAAI},
  year={2025},
  pages={9589--9597}
}


\end{document}